# Geometry and collective bubble dynamics govern force generation in bubble-driven acoustic robots

Ali Amini[1*], Gaurav Gardi[1], Amirreza Aghakhani[2], Metin Sitti[1*,3]

1. Department of Physical Intelligence, Max Planck Institute for Intelligent Systems, Stuttgart, Germany.
2. Microrobotic Biomedical Systems Department, Institute of Biomaterials and Biomolecular Systems, University of Stuttgart, Stuttgart, Germany.
3. School of Medicine and College of Engineering, Koc University, Istanbul, Turkey.

## Abstract

Small-scale acoustic robots can be actuated remotely through bubbles embedded in their surface. However, increasing the number of bubbles does not necessarily increase the total force. Here, we investigate how the geometry surrounding the bubbles and their collective response within bubble arrays govern force generation and scaling. We show that adding confining rails and partial shells around the bubble openings breaks the symmetry of the local acoustic field and bubble oscillations. This symmetry breaking redirects the bubble-driven fluid motion and generates a directional force. As the arrays grow, however, the bubbles no longer respond independently. Their oscillations depend on how the acoustic wave reaches the array and on interactions with neighboring bubbles. These effects can suppress bubble oscillations and reduce the additional force gained by adding more bubbles. We find that the total force can instead be described by the collective oscillation of all bubbles in the array together with the bubble size. This relation captures the force across different array geometries and acoustic boundary conditions over more than four orders of magnitude. To avoid the suppression that develops in long arrays, we distribute the bubbles across multiple shorter parallel rails, increasing the generated force. Using this architecture, the robots achieve acoustically driven locomotion on flat and inclined surfaces, in fluids with increased viscosity, and through tortuous and branched confined paths under magnetic steering. These results establish collective bubble response and array architecture as key design principles for scaling the force of small-scale acoustic robots.

***Emails: Amini@is.mpg.de ; Msitti@ku.edu.tr;**

# Introduction

Small-Small-scale robotic systems are increasingly being developed to operate in confined and hard-to-access environments, with potential applications in targeted drug delivery[1,2], sensing[3], and non-invasive, localized interventions[4,5]. Such environments often favor designs that avoid bulky onboard power units and mechanical connections for actuation and control. This has motivated the development of untethered robotic systems remotely actuated remotely by magnetic[6], optical[7], and acoustic fields[8]. Acoustic actuation is particularly attractive because acoustic waves can propagate through optically opaque media without requiring specialized responsive materials.

Gas bubbles provide an efficient mechanism for converting acoustic energy into mechanical motion. Near resonance, bubble oscillations generate strong local fluid motion[9,10]. This effect has been used for propulsion[11–13], pumping[14,15], mixing[16], and manipulation[17,18]. However, intense bubble oscillations do not inherently produce net directional flow.

A preferred flow direction generally requires symmetry breaking[19,20]. Previous systems have introduced this asymmetry through the robot body[21] or the geometry and arrangement of bubble openings[22]. These studies show that geometry near bubble openings can shape bubble-driven flow. However, how structures around each bubble control flow direction and force remains unclear.

Directional flow alone is not sufficient for a scalable robotic system. Mechanical output must also increase predictably as actuators are added. Arrays of acoustically driven bubbles can generate greater propulsion or force[12,18,23], yet the output does not necessarily scale directly with bubble number[12]. Neighboring bubbles are not independent. They interact through the acoustic field, and the oscillation of one bubble can modify the response of others[24,25]. Bubble response can also depend on the direction of acoustic excitation and nearby boundaries[26,27]. This sensitivity is particularly relevant in bounded, fluid-filled environments. Adding bubbles therefore changes more than the number of force-generating elements. It can also alter the oscillatory response of the array. However, how these collective changes govern force scaling remains unresolved.

This creates a central design challenge for bubble-driven acoustic robots: bubble number alone may not provide a reliable basis for scaling mechanical output. A predictive framework is therefore needed to identify the collective bubble response and how it relates to the force generated by the array. It must also determine how that response changes as more bubbles are added. Such a framework is necessary for understanding and designing scalable acoustic robotic systems.

Here we investigate how local geometry, collective bubble response, and actuator arrangement govern force generation and scaling in a bubble-driven acoustic robot. We first determine how geometric features, including rails and shells, shape directional flow and force. We then examine how increasing bubble number affects the collective oscillatory response and net force under different acoustic boundary conditions. We show that the rails and shells can strongly modify and even reverse fluid transport, while the propulsion force remains positive across the investigated geometries. Moreover, we show that increasing bubble number does not necessarily increase force. Individual bubble oscillations can become strongly suppressed and nonuniform as the array grows. We further show that, across bubble sizes, array configurations, and acoustic boundary conditions, number of bubbles alone does not predict force. Instead, force is described by the collective oscillatory response together with bubble diameter. Finally, we find that distributing bubbles across multiple shorter rails mitigates the suppression observed in a single long array. Together, these results provide a physical framework for force scaling in multi-bubble acoustic robots.

# Results and discussion

The acoustic robot consists of an array of gas-filled cavities positioned between two parallel rails, with each cavity opening partially surrounded by a semi-circular shell (Fig. 1 a). We use the bubble diameter, $D_{bub}$, as the characteristic geometric length scale and define the other geometric dimensions relative to it. The bubble pitch and wall distance are given by $L_{pitch} = C_{pitch} . D_{bub}$ and $L_{wall} = 2C_{wall} . D_{bub}$, respectively. The rail height is defined as $h_{rail} = C_{rail} . D_{bub}$, while the shell height is $h_{shell} = C_{shell} . h_{rail}$, and the orifice diameter is $D_{orif} = C_{orif} . D_{bub}$. This parameterization allows the surrounding geometry to be varied systematically while preserving its scale relative to the bubble size.

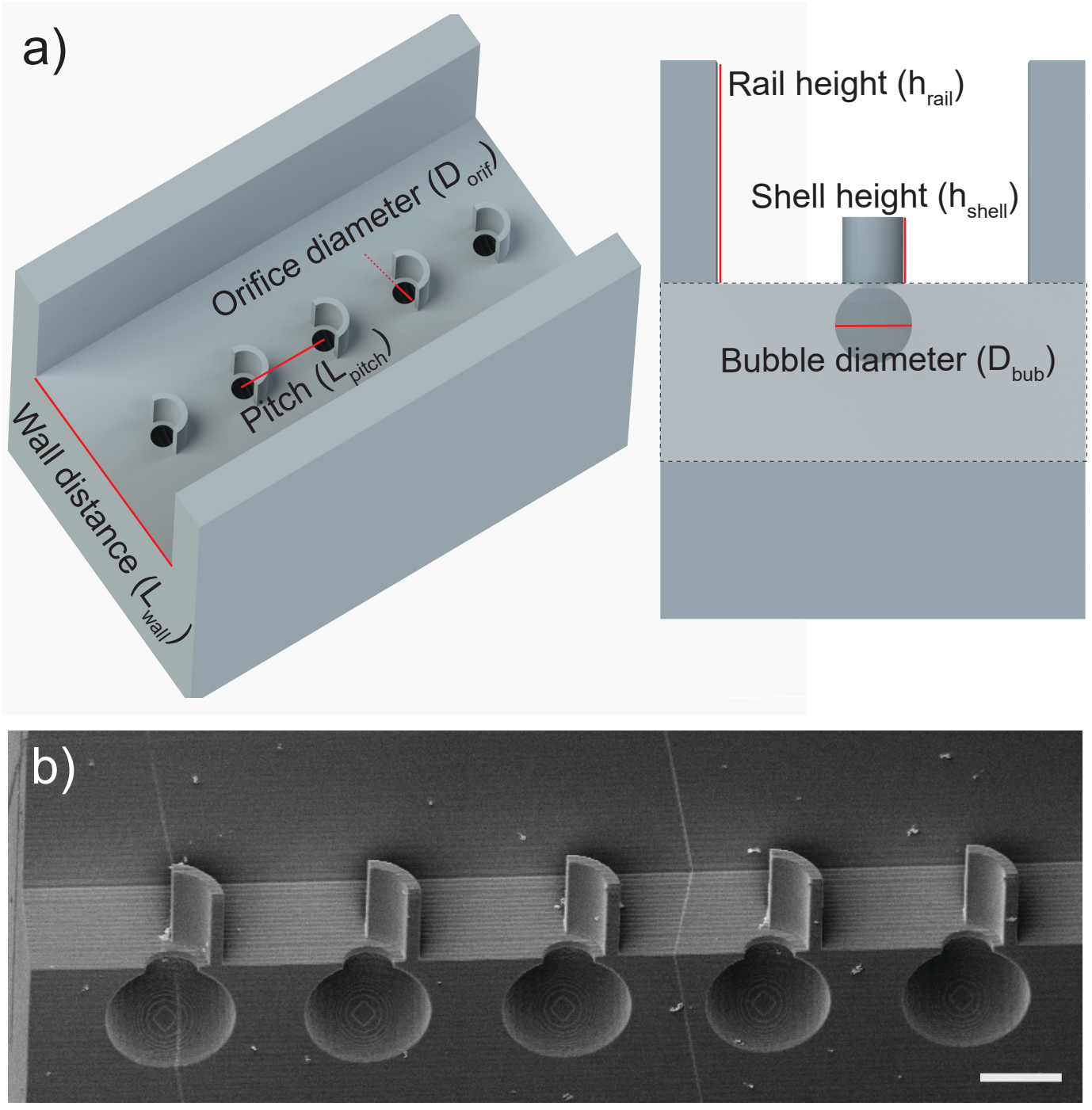

*Figure 1. Robot geometry and fabrication. **a)** Robot design and geometric parameters, defined relative to the bubble diameter, $D_{bub}$. **b)** Cross-sectional SEM image of the fabricated robot. Scale bar is 50 µm.*

During operation, the robot is positioned with the shell and cavity openings facing the glass substrate. A piezoelectric transducer bonded to the substrate provides acoustic excitation, and the robot moves within a PDMS-walled chamber bounded to the glass surface (Fig. S1). Cross-sectional scanning electron microscopy (SEM) confirms the fabricated cavity, channel, rail, and shell features of the robot (Fig. 1 b). The same architecture can be exended to larger arrays, as shown by a robot with four rows of six bubbles in Fig. S2.

## Shell and rail geometry govern acoustic streaming direction.

Having established the shell-and-rail architecture, we first examined how the shell modifies the bubble-driven flow around the robot. Experiments were performed using four-bubble robots with otherwise identical geometries, either with or without the shell, under the same acoustic excitation conditions. The motion of tracer particles was analyzed using particle tracking to reconstruct the flow field, shown as the normalized velocity magnitude $V/V_{max}$ (Fig. 2 a-b). Without the shell, the flow spread in multiple directions around the bubbles, whereas the shell reorganized the flow into a more preferential direction. This difference is also evident in the velocity-orientation maps shown in the insets: the velocity vectors span a broad range of orientations without the shell but become concentrated within a narrower range of directions when the shell is present. Together, these measurements show that the shell strongly reorganizes the local bubble-driven streaming and promotes directional fluid transport.

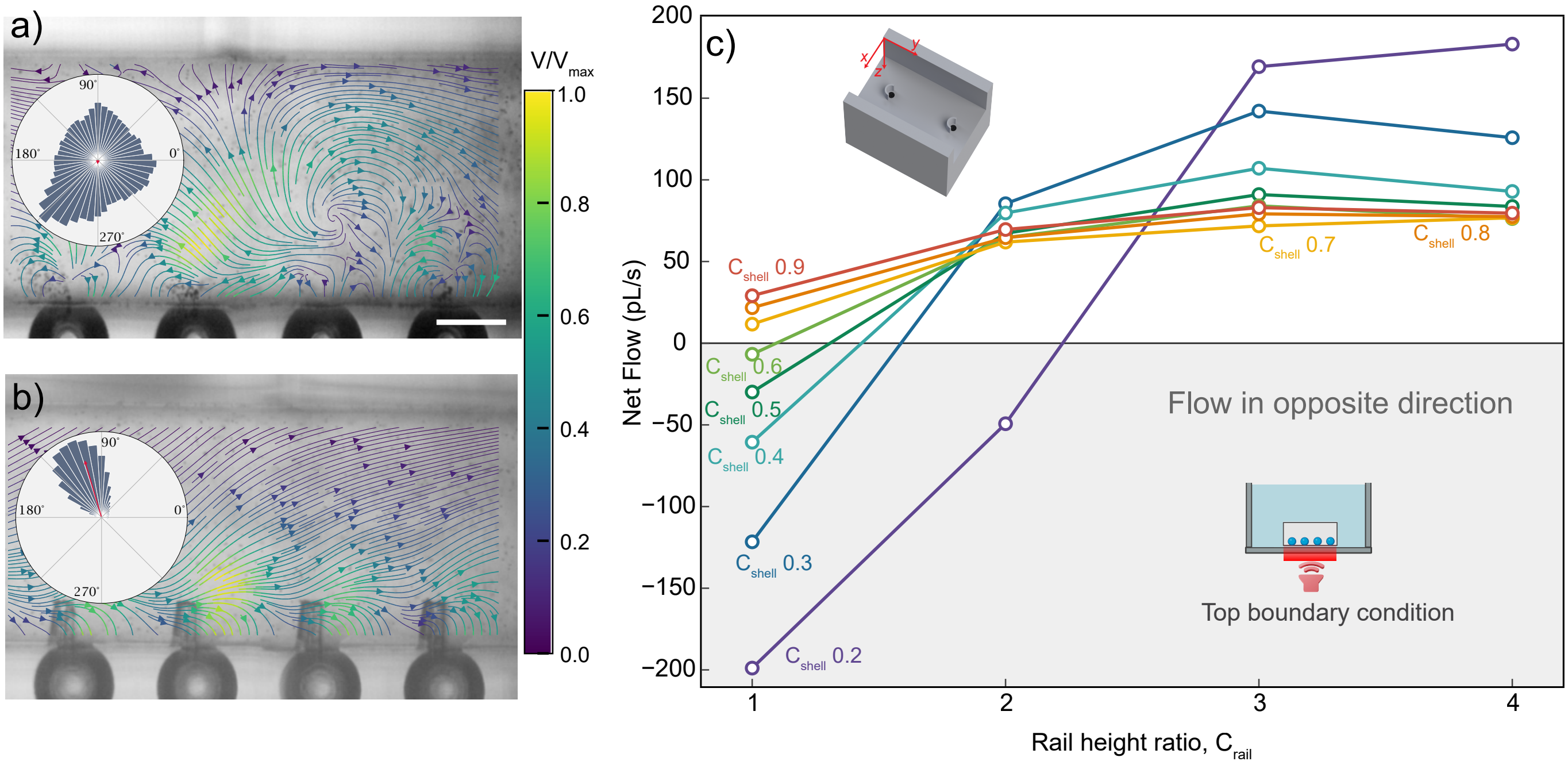

*Figure 2. **Shell and rail geometry govern flow direction. a,b,** Fluid velocity fields around four-bubble robots without **(a)** and with **(b)** the surrounding shell. Streamlines are colored by normalized velocity magnitude, V/Vmax, and the polar insets show the distribution of velocity orientations. **c,** Simulated net flow, Qnet, under the Top boundary condition as a function of rail height ratio, Crail, for different shell height ratios, Cshell. Positive and negative values indicate flow in the intended and opposite directions, respectively.Scale bar is 150 µm.*

We next used a two-bubble numerical model in COMSOL to systematically examine how the geometry controls this behavior. Unless otherwise stated, the simulations in this section used the Top boundary condition, in which the acoustic wave was applied uniformly from above the bubble array. This provided a uniform acoustic excitation across the array. Unless varied explicitly, the geometric parameters were fixed at $D_{bub}$ = 30µm, $C_{pitch}$ = 1.5, $C_{wall}$ = 2, and $C_{orif}$ = 0.3. Frequency sweeps were used to determine the resonance frequency of each configuration from the maximum mean bubble-volume oscillation (Fig. S3). All simulations were then performed at the identified resonance frequency. We then used the model vary the remaining geometric parameters independently and used the net flow, $Q_{net}$, to quantify the magnitude and direction of fluid transport.

The resulting flow direction depended strongly on the relative rail and shell heights. Varying $C_{rail}$ from 1 to 4 and $C_{shell}$ from 0.2 to 0.9 produced both positive and negative values of $Q_{net}$, corresponding to forward and reverse flow, respectively (Fig. 2 c). At $C_{rail}$ 1, low shell heights produced reverse flow, with $Q_{net}$ reaching approximately -199 *pL/s* at $C_{shell}$ 0.2. Increasing the shell height shifted $Q_{net}$ toward positive values and eventually restored forward flow. Increasing the rail height produced an even stronger change: at $C_{rail}$ 2, reverse flow was limited to the lowest shell height, whereas forward flow was obtained across all tested $C_{shell}$ values at $C_{rail}$ 3 and 4. Mapping $Q_{net}$ across the $C_{rail}$-$C_{shell}$ parameter space therefore revealed a clear transition between forward- and reverse-flow regimes (Fig. S4).

The arrow maps of simulated flow fields help explain this transition (Fig. S5). For $C_{rail}$ 3 and $C_{shell}$ 0.3, sufficient space above the bubbles allows a well-developed recirculating flow structure to form, resulting in transport in the intended direction (Fig. S5 a). Reducing the rail height to $C_{rail}$ 1 at the same shell height alters this circulation and reverses the net flow (Fig S5 b). Interestingly, forward flow is recovered for the same short rail when the shell height is increased to $C_{shell}$ 0.8. In this configuration, the taller shell limits the interaction between neighboring bubbles, and allow the forward-flow pattern to re-emerge (Fig. S5 c). Thus, both sufficient space above the bubbles and the coupling between neighboring bubbles appear to govern the flow direction.

We next examined whether additional geometric parameters altered the flow direction. Varying $C_{pitch}$ changed the magnitude of $Q_{net}$ but preserved the directional behavior established by $C_{rail}$ and $C_{shell}$ (Fig. S6 a-b). Similarly, variations in $C_{wall}$ modified $Q_{net}$ without reversing the flow regime for the tested configurations (Fig. S7 a-b). Finally, a map of $C_{pitch}$ and $C_{orif}$ showed substantial variation in $Q_{net}$ across the parameter space but no change in flow direction (Fig. S8).

Together, these results show that the shell-and-rail architecture can generate directional flow. $C_{rail}$ and $C_{shell}$ primarily determine the direction of the flow, whereas $C_{pitch}$, $C_{wall}$, and $C_{orif}$ only control the magnitude of the resulting flow over the tested parameter ranges.

## Shell-induced symmetry breaking drives directional force.

We next examined whether the shell-and-rail architecture also affects the resulting propulsion force, beyond redirecting the streaming flow**.** We considered the same two-bubble configuration with $D_{bub}$ = 30µm under the top acoustic boundary condition and varied $C_{rail}$ from 1 to 4. Without the shell, $F_{net,y}$ remained close to zero, ranging from approximately -0.005 to 0.023 µN (Fig. 3 a). Adding the shell increased the positive Y-directed force by more than an order of magnitude, with $F_{net,y}$ ranging from 0.77 to 1.14 µN. Thus, the shell not only redirects the flow but also generates a substantial net force along the intended direction.

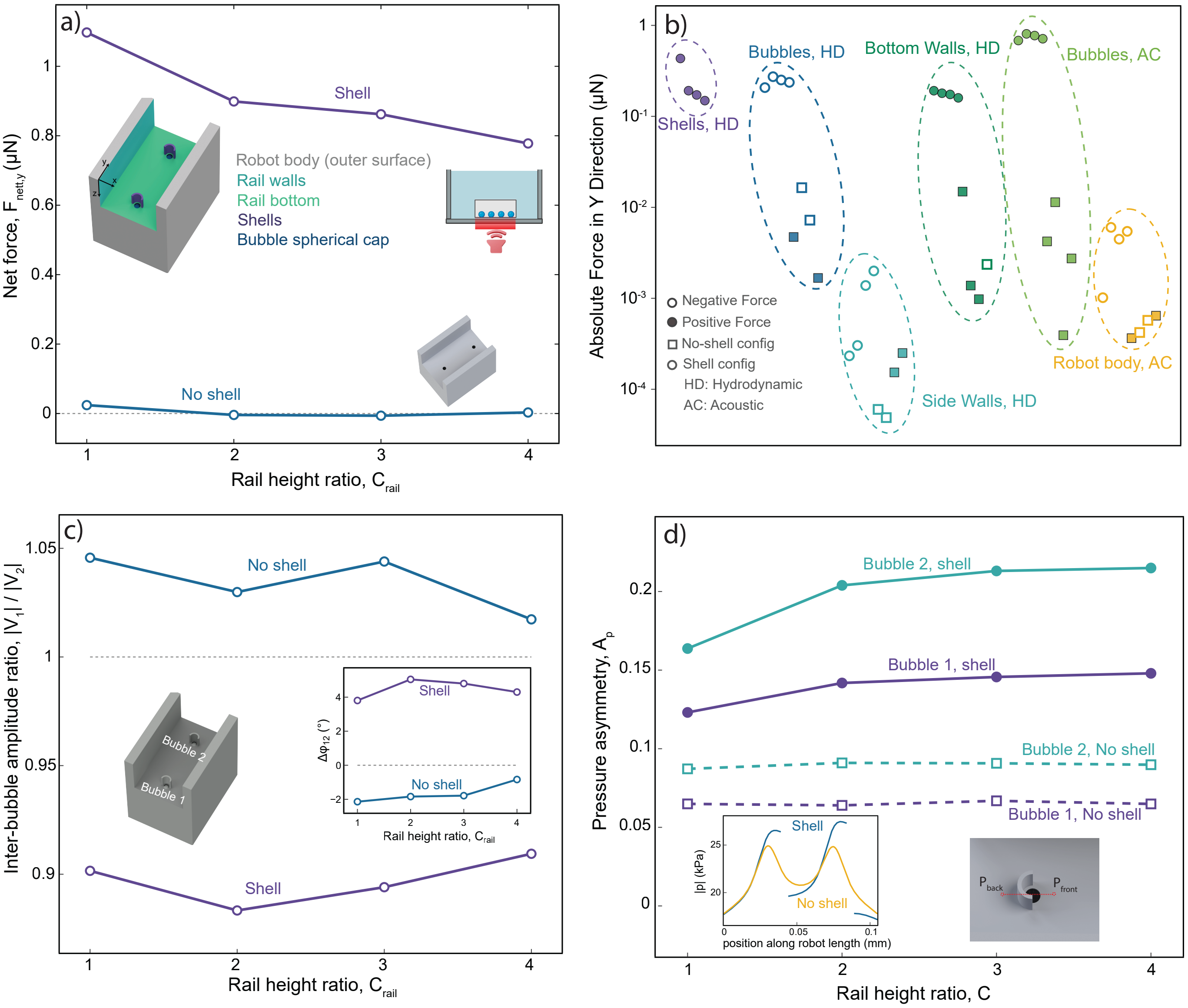

*Figure 3. **Shell-induced symmetry breaking drives directional force. a)** Net force in the Y direction, $F_{net,y}$, as a function of $C_{rail}$, for two-bubble configurations with and without the shell. **b)** Decomposition of $F_{net,y}$ into hydrodynamic (HD) and acoustic (AC) contributions from the shells, bubbles, side walls, bottom walls, and robot body. The absolute magnitude of each contribution is shown on a logarithmic scale; filled and open markers indicate positive and negative force values, respectively, and circles and squares denote shell and no-shell configurations. **c)** Ratio of the oscillation amplitudes of bubbles 1 and 2, $|V_1|/|V_2|$, as a function of $C_{rail}$. The inset shows the corresponding phase difference, $\Delta\varphi_{12}$. **d)** Acoustic pressure amplitude sampled above the two bubbles, showing the pressure asymmetry introduced by the shell. All simulations use a two-bubble configuration with $D_{bub}$ = 30 µm under the Top acoustic boundary condition.*

Force decomposition showed that this increase does not arise solely from the hydrodynamic force acting directly on the shell (Fig. 3 b). The shell hydrodynamic contribution ranged from approximately 0.15 to 0.43 µN. However, larger changes were observed in the forces acting on the bubbles and surrounding boundaries. In particular, the acoustic force on the bubbles reached approximately 0.68–0.81 µN with the shell, compared with less than 0.012 µN without it. Hydrodynamic forces on the bottom boundary also increased to approximately 0.16–0.19 µN. Conversely, the hydrodynamic force on the bubbles acted predominantly in the negative Y direction. These results show that the shell changes the force balance throughout the system, rather than contributing only through its direct hydrodynamic force.

We therefore tested whether the shell alters the bubble oscillations themselves. Without the shell, the two bubbles oscillated with similar amplitudes, with |V1|/|V2| between 1.02 and 1.05 across the $C_{rail}$ sweep (Fig. 3 c). With the shell, however, this ratio decreased to 0.88–0.91, suggesting a consistent asymmetry between the two nominally identical bubbles. The phase relation changed simultaneously. The shell produced a phase difference of approximately 3.8–5.0°, whereas the no-shell configuration showed a smaller phase difference of opposite sign, from approximately -2.1 to -0.8° (Fig. 3 c, inset).

We next examined whether the shell altered the local acoustic field as well. We quantified the local pressure asymmetry using $A_p$, defined from the acoustic-pressure amplitudes on opposite sides of each bubble (Fig. 3 d). Introducing the shell increased $A_p$ across the investigated $C_{rail}$ range, indicating a more asymmetric local pressure field around the bubbles. The pressure profiles also show a stronger variation along the robot in the presence of the shell, compared with the smoother distribution without it (Fig. 3 d-inset). Together, these results show that the shell breaks the symmetry of both the local acoustic field and the bubble response leading to a substantial directional force.

We further examined how the net force depended on rail and shell structures by varying $C_{rail}$ from 1 to 4, and $C_{shell}$ from 0.2 to 0.8 (Fig. S9). Positive forces in Y directino were maintained across the investigated shell geometries, but their magnitude depended strongly on both parameters. The largest forces occurred for low $C_{rail}$ and low $C_{shell}$, approaching 1 µN, whereas the curves progressively converged to approximately 0.68–0.71 µN at $C_{rail}$ 4. Force decomposition across this parameter space confirms that the acoustic force on the bubbles remains the dominant positive contribution, while shell and boundary hydrodynamic forces provide additional contributions (Fig. S10). This broader sweep therefore confirms that the strong directional force is maintained across a broad range of $C_{\text{rail}}$ and $C_{\text{shell}}$ values.

In addition to producing in-plane propulsion, the acoustic excitation generates a substantial force normal to the supporting surface. Across $C_{rail}$ from 1 to 4 and $C_{shell}$ 0.3, $F_{net,z}$ remained positive for both shell and no-shell configurations ( Fig. S11), indicating a persistent force toward the surface. The no-shell configuration produced the larger normal force, decreasing from approximately 4.71 to 3.93 µN across the sweep, compared with approximately 4.04 to 3.47 µN with the shell. Thus, introducing the shell enables directional propulsion while moderately reducing, but not eliminating, the normal force toward the substrate.

Decomposition of $F_{net,z}$ shows that this normal force is dominated by hydrodynamic and secondary Bjerknes contributions (Fig. S12). Over the wider range of $C_{rail}$ from 1 to 4 and $C_{shell}$ from 0.2-0.9, the hydrodynamic contribution was approximately 1.5–2.1 µN, while the Bjerknes contribution ranged from approximately 1.9 to 2.7 µN. Acoustic radiation forces were considerably smaller, below 0.10 µN (Supplementary Fig. S13). These forces also greatly exceeded the effective gravitational contribution from weight minus buoyancy. Thus, a strong normal force is maintained across all investigated $C_{\text{rail}}$ and $C_{\text{shell}}$ values, together with the positive Y-directed force required for propulsion.

## Boundary conditions govern force scaling.

The preceding analysis considered configurations in which the acoustic field reached the bubbles from the top, providing nearly uniform excitation across the robot. In practice, however, access to the robot can constrain the direction from which the acoustic wave is applied. We therefore examined how the acoustic boundary condition affects performance as the number of bubbles is increased. In addition to the top boundary condition, we considered excitation from the front opening of the channel and simultaneous excitation from both sides.

The resulting force scaling depends strongly on the boundary condition (Fig. 4 a). Under top excitation, the net force increases approximately monotonically with bubble number, from 0.85 µN for N = 2 to 2.39 µN for N = 10. In contrast, Front excitation produces progressively lower forces as the array grows, decreasing from 0.82 µN at N = 2 to 0.29 µN at N = 10. Excitation from both sides initially increases the force from 1.01 µN at N = 2 to 1.28 µN at N = 4. However, adding more bubbles provides no benefit and ultimately reduces the force to 0.83 µN at N = 10. Thus, increasing the number of bubbles does not by itself guarantee an increase in mechanical output.

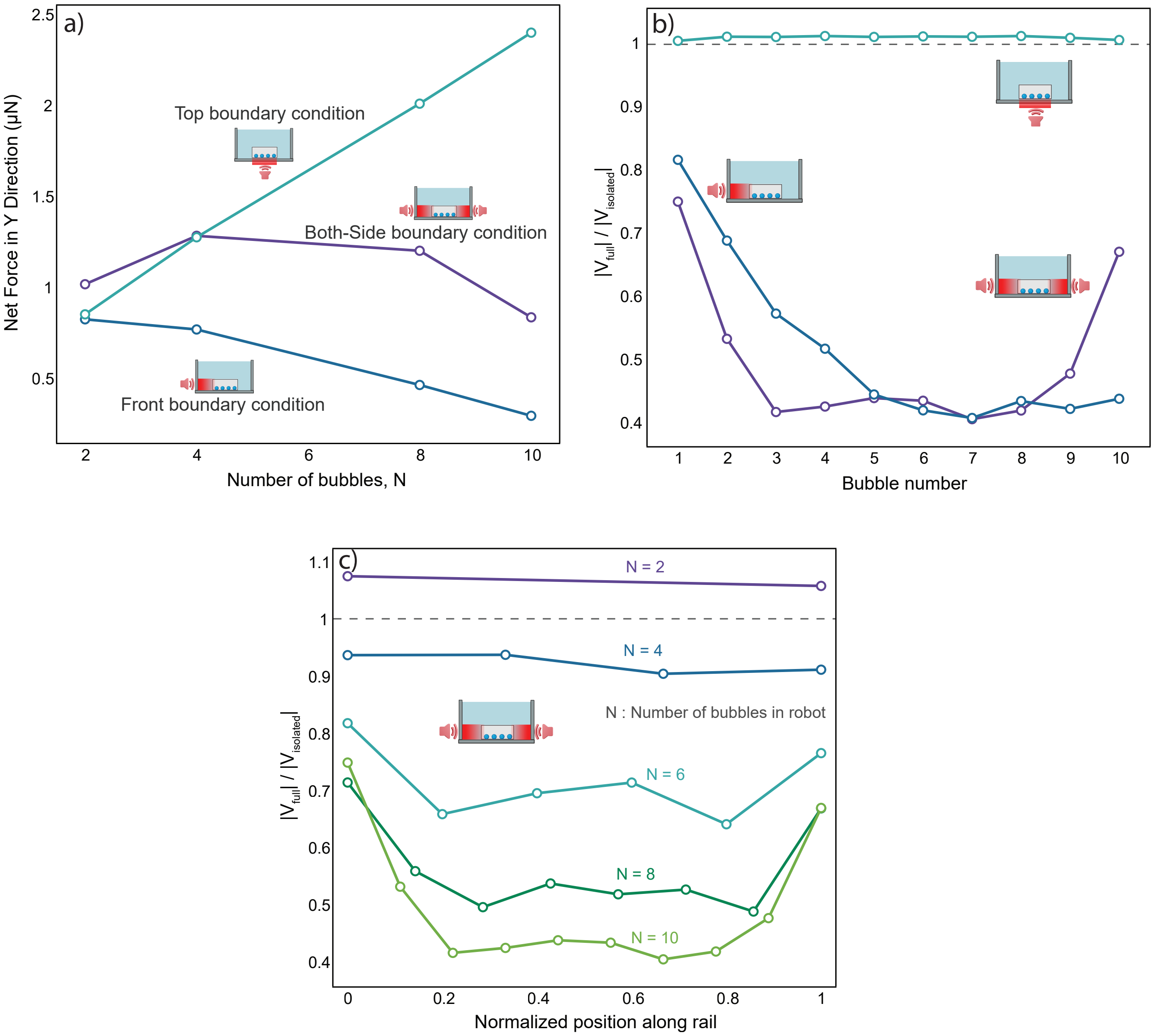

*Figure 4. **Boundary conditions govern force scaling. a)** Net force as a function of bubble number,* N*, under Top, Front, and Both-side acoustic excitation. Force increases with* N *under Top excitation, decreases under Front excitation, and first increases and then decreases under Both-side excitation. **b)** Oscillation amplitude of each bubble in the full 10-bubble array relative to the amplitude of the same bubble when activated individually, shown for the three boundary conditions. **c)** Effect of bubble number on this relative oscillation amplitude under Both-side excitation at fixed rail length.*

To identify the origin of this behavior, we compared the oscillation amplitude of each bubble in the 10-bubble array with that of the same bubble activated individually within the otherwise identical geometry (Fig. 4 b). For each bubble, the ratio $|V_{full}|/|V_{isolated}|$ compares its oscillation amplitude when all bubbles are active with its amplitude when that same bubble is active alone and all others are inactive. This comparison therefore reveals how the presence of the other bubbles modifies the bubble response. Under Top excitation, this ratio remains nearly constant at approximately 1.01 across the entire array, suggesting that incorporation into the full array has little effect on the individual bubble amplitudes. The side-driven configurations show a markedly different response. Under Front excitation, the ratio decreases from 0.82 for the bubble closest to the sound source to 0.41–0.44 for the bubbles farther along the array, indicating stronger suppression with increasing distance from the source. With excitation from both sides, the edge bubbles are less suppressed relative to their isolated response, whereas the interior bubbles decrease to approximately 0.41–0.44.

The full-array and isolated-bubble amplitudes further clarify the differences between the boundary conditions. Under Top excitation, the full-array and isolated-bubble responses nearly overlap across the entire array, indicating little additional suppression from neighboring bubbles (Fig. S14). For Front excitation, even the isolated-bubble response decreases strongly along the rail, showing that attenuation of the applied field contributes to the spatial variation of bubble oscillation (Fig. S15). However, the full-array response falls below the isolated-bubble response and decreases more strongly along the rail. This suggests additional suppression caused by the presence of the other bubbles. By contrast, the isolated-bubble response under Both-side excitation remains comparatively uniform, while the full array develops a strong interior minimum (fig S16). The suppressed response in this case therefore cannot be explained by weaker incident excitation in the channel interior alone**.**

We next tested whether this interior suppression was caused by the rail length or the number of bubbles. To distinguish these effects, we fixed the rail length while varying N from 2 to 10 under the Both-sides boundary condition, with the first and last bubbles retained at the two ends of the rail (Fig. 4 c). With only two bubbles, the full-array response is slightly larger than the isolated response, with $|V_{full}|/|V_{isolated}| \approx 1.06–1.08$. The ratio decreases systematically as additional bubbles are introduced into the same space. For $N = 4$ it remains close to 0.92, whereas for $N = 6$, 8, and 10, suppression becomes progressively stronger toward the interior of the array. At $N = 10$, the interior bubbles retain on average only approximately 45% of their isolated oscillation amplitude. Because the rail length is fixed throughout this comparison, this progressive suppression cannot be attributed simply to a longer propagation distance. Instead, increasing the number of bubbles modifies the local acoustic environment and further suppresses the oscillation of the interior bubbles.

Together, these results show that scaling the robot cannot be treated as simple addition of identical bubble actuators. Under Top excitation, individual bubble amplitudes remain nearly unchanged as the array grows, allowing force to increase with N. Under side-driven excitation, however, adding bubbles increasingly suppresses the response of bubbles within the array, so the gain from additional actuators diminishes and can eventually reverse. The response of each bubble therefore depends on both the boundary condition and the other bubbles in the array, making bubble number alone insufficient to predict force scaling.

## Collective bubble response and size govern array force.

The heterogeneous bubble responses identified in Fig. 4 suggest that bubble number alone is insufficient to describe the mechanical output of an array. Bubbles within the same array can oscillate with very different amplitudes depending on their position and the boundary condition. We therefore sought a measure that accounts for the response of all individual bubbles. For bubble $i$, the complex volume oscillation is $V_i = V_{i,Re} + jV_{i,Im}$, with amplitude $|V_i| = \sqrt{\left(V_{(i,Re)}^2 + V_{(i,Im)}^2\right)}$. We define the collective bubble response of an N-bubble array as

$$S_2 = \sum_{i=1}^{N} |V_i|^2$$

Unlike bubble number or mean amplitude alone, $S_2$ accounts for the individual oscillation amplitudes throughout the array. It can equivalently be expressed as $S_2 = N.\overline{V^2}(1 + \mathrm{CV}^2)$, where $\bar{V}$ is the mean bubble oscillation amplitude and $CV$ is the coefficient of variation of the amplitudes. Thus, $S_2$ combines bubble number ($N$), mean oscillation amplitude ($\bar{V}$), and amplitude heterogeneity ($CV$) in a single measure. This is particularly important for the Front and Both-sides boundary conditions, where Fig. 4 showed strong variations in bubble response along the array.

Figure 5a tests whether $S_2$ predicts the net force across different array configurations. For each bubble diameter, force varies approximately linearly with $S_2$, despite changes in bubble number, pitch, and acoustic boundary condition. The diameter-dependent response can therefore be written as $F = k(D).S_2$.

The linear relations were constrained through the origin, consistent with the force approaching zero as bubble oscillation vanishes. Across bubble diameters, $R^2$ ranges from 0.994 to 1.000, with relative *RMSE* values from 7.6% to 26.4%. For convenience, we define $S_2^* = S_2/10^{-30}$, so that the coefficient $k(D)$ relates force directly to the scaled bubble response. Although the data for each diameter follow a linear trend, the force–$S_2^*$ relation varies with bubble diameter. Hence, although $S_2$ captures the effect of collective bubble oscillation on force, an additional size-dependent term is required to account for differences between bubble diameters.

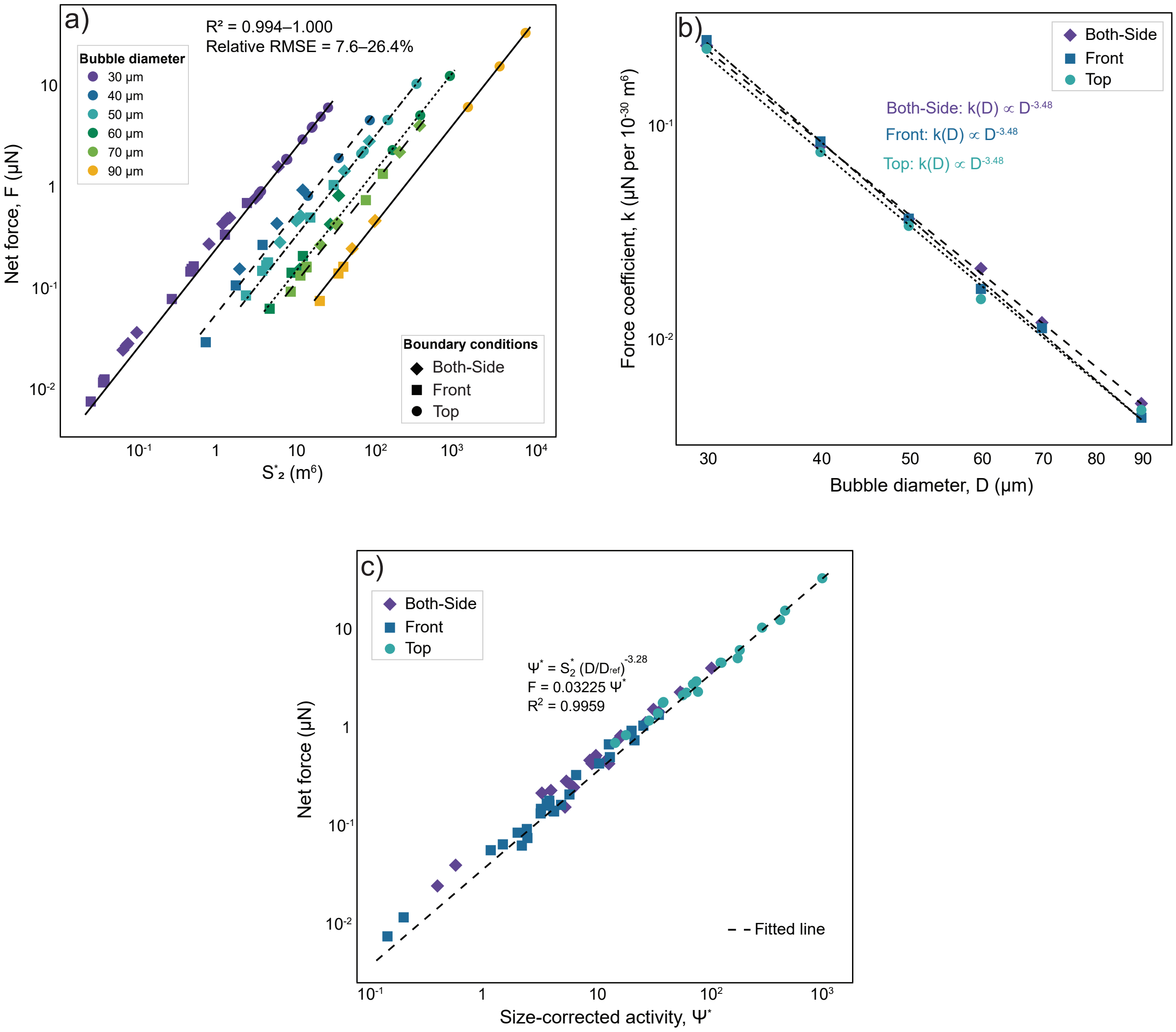

*Figure 5. **Collective bubble response governs array force. a)** Net force as a function of the collective bubble response, $S_2$. **b)** Diameter dependence of the force coefficient, k(D), for the Both-sides, Front, and Top boundary conditions. **c)** Collapse of the full dataset using the diameter-corrected collective response, $\Psi^*$. The dataset spans bubble diameters of 30–90 µm, arrays of 2–10 bubbles, multiple pitches, and all three acoustic boundary conditions.*

We next asked whether this remaining diameter dependence could be described systematically across the different acoustic boundary conditions.

We therefore grouped the same data by boundary condition and plotted the force coefficient $k(D)$ as a function of bubble diameter (Fig. 5 b). In all three cases, the force coefficient decreases strongly with bubble diameter and follows an approximate power law, $k(D) \propto D^p$. The exponent $p$ values are -3.48, -3.70, and -3.57 for Both-sides, Front, and Top, respectively, with corresponding $R_2$ values of 0.9991, 0.9988, and 0.9956. The close agreement between these exponents is notable because the three boundary conditions produce markedly different acoustic fields and spatial bubble-response profiles. This indicates that the effect of bubble size on the relation between collective oscillation and force is largely independent of the acoustic boundary condition.

This common diameter dependence motivates incorporating bubble diameter directly into $S_2^*$. We therefore define the diameter-corrected quantity $\Psi^* = S_2^* \left(D/D_{ref}\right)^p$ with $D_{ref}$ = 50 µm. A single fit to the full dataset yields a p value of -3.2825, slightly smaller in magnitude than the individual exponents obtained for the three boundary conditions in Fig. 5 b. Using this global exponent, the data spanning bubble diameters from 30 to 90 µm, arrays containing 2 to 10 bubbles, multiple pitches, and all three acoustic boundary conditions collapses onto a single relation of $F = 0.03225\Psi^*$(Fig. 5 c). This relation covers forces from approximately 0.008 to 34 *µN* and more than four orders of magnitude in $\Psi^*$. Together, these results show that bubble response and diameter can jointly describe force across the investigated configurations.

We next considered the physical origin of this diameter dependence. The observed inverse size trend is close to $D^{-3}$, consistent with the $D^3$ dependence of bubble volume. The measured exponent is slightly steeper, indicating that bubble volume alone does not fully explain the observed size dependence. This difference indicates that bubble volume alone does not fully explain the observed size trend. We therefore treat the exponent as an empirical scaling for the present system rather than attributing it to a single physical mechanism.

Overall, this scaling provides a compact framework for relating the collective bubble response to the force generated by the array across the investigated configurations.

## Multi-rail architecture improves force scaling and supports locomotion.

The preceding results show that increasing bubble number does not necessarily increase force when the actuators are arranged along a single confined channel. This limitation suggests an alternative scaling strategy: increasing the number of bubbles by expanding the array laterally rather than longitudinally. We therefore compared a single long rail with a multi-rail architecture that distributes the same number of bubbles across multiple shorter, parallel rails (Fig. 6 a). For the single rail, increasing the bubble number from 6 to 24 progressively reduced the net force from approximately 2.2 µN to nearly zero. In contrast, the multi-rail configuration produced an approximately proportional increase in force, reaching approximately 15.6 µN with 30 bubbles. These results suggest a practical design principle consistent with the force reduction observed for long arrays in Fig. 4: large bubble arrays should be scaled wide rather than long.

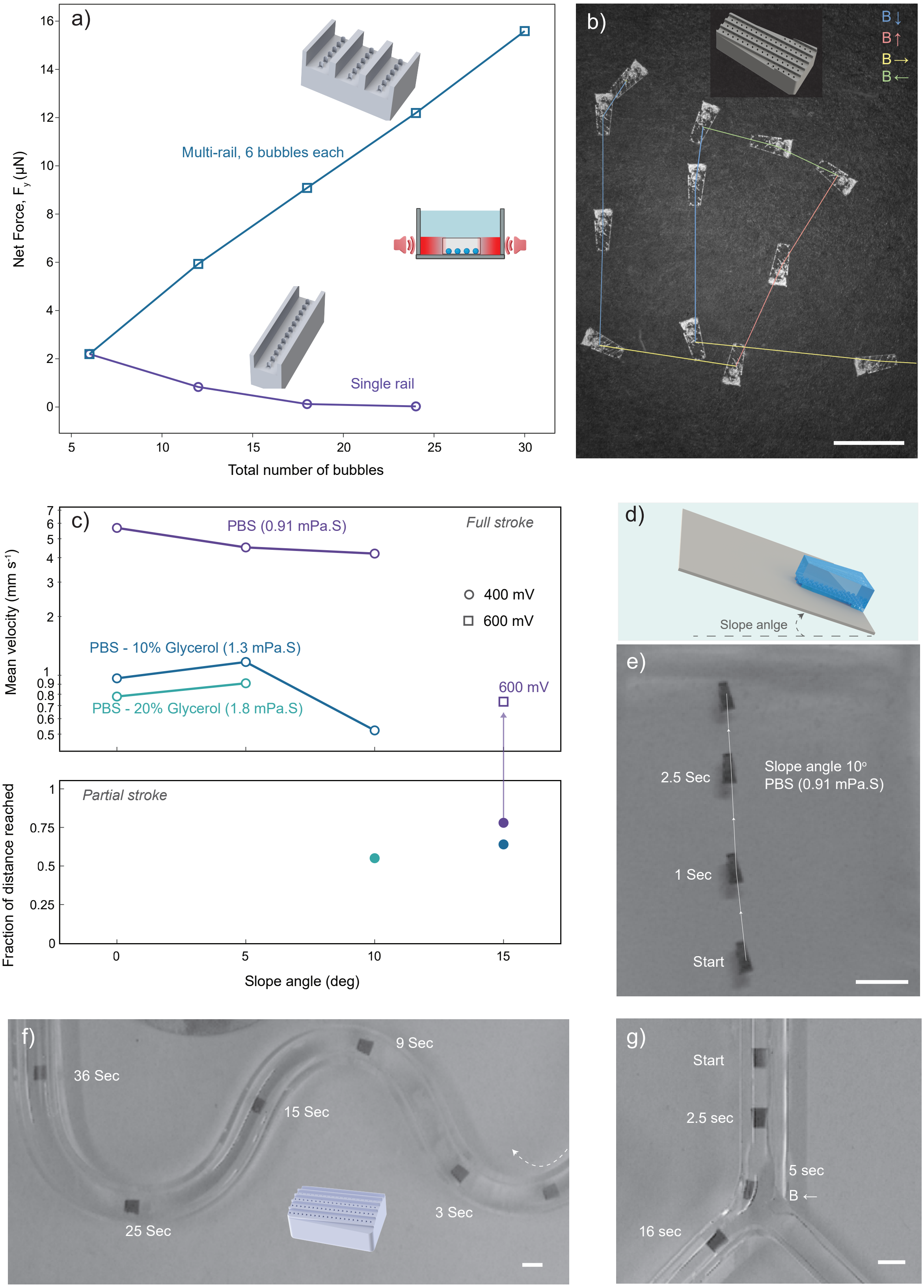

*Figure 6. **Multi-rail architecture improves force scaling and supports locomotion. a)** Simulated net force for single- and multi-rail configurations as the total number of bubbles is increased. Multi-rail arrays contain six bubbles per rail, with additional bubbles introduced by adding parallel rails. **b)** Overlay of robot positions during locomotion on a flat surface, showing acoustic propulsion and magnetic steering. **c)** Mean velocity and fraction of the traveled distance on inclined surfaces in PBS and PBS–glycerol mixtures of increasing viscosity. Open symbols indicate completion of the full stroke; filled symbols indicate partial travel. The 15° PBS condition is additionally shown at an increased acoustic input of 600 mV. **d)** Schematic of the inclined-surface experiment. **e)** Overlay of robot positions during uphill locomotion on a 10° slope in PBS. **f)** Robot locomotion through a tortuous channel. **g)** Magnetically guided navigation through a branched channel. Scale bars are 3mm.*

We next tested whether this architecture could provide controlled locomotion experimentally. For these experiments, we used a multi-rail robot containing 62 bubbles of 70 µm in diameter, distributed across 5 parallel rails (Fig. 6 a-inset). The robot had a triangular shape and a total length of 1.7mm, with its pointed end aligned with the positive force direction to reduce hydrodynamic resistance during forward motion. To enable magnetic steering, the robot was coated with a 300-nm nickel layer, followed by a thin gold layer to limit nickel oxidation. In the experiments, this acoustic excitation was provided by a piezoelectric transducer coupled directly to the glass substrate. Particle-tracking measurements along a bubble array showed a spatially nonuniform response under this experimental configuration (Fig. S17). The results confirm that the experimental system differs from the idealized Top boundary condition considered in Fig. 4.

On a flat surface, the robot travelled continuously under acoustic excitation while an externally applied magnetic field controlled its direction (Fig. 6 b and Video SV-1). The robot could also be redirected several times along its trajectory while acoustic excitation continuously provided propulsion. In a control experiment without acoustic.

excitation, the same magnetic field rotated the robot but did not produce translational motion (Video SV-2). This confirms that the magnetic field provides steering, whereas forward propulsion is generated by bubble oscillation under acoustic excitation.

We then challenged the robot with inclined surfaces and increased fluid viscosity (Fig. 6 c-d). In PBS (0.91 mPa s), the robot completed the full 20-mm course at slopes up to 10° under a 400 mV input, although its mean velocity decreased as the slope increased. The robot also completed the course in PBS with 10 wt% and 20 wt% glycerol, corresponding to viscosities of approximately 1.3 and 1.8 mPa s, respectively. At higher slopes and viscosities, the robot traveled only part of the available distance before stopping, suggesting that the combined gravitational and viscous resistance approached the available propulsive force under the tested voltage and geometry. The effect of acoustic input was further tested at a 15° slope in PBS. At 400 mV, the robot traveled only approximately 50% of the course before stopping, whereas increasing the input to 600 mV enabled it to complete the full course. These results show that increasing the acoustic input can increase the available propulsion sufficiently to overcome the greater resistance at this slope. An overlay sequence further shows continuous uphill motion on a 10° slope in PBS, with the robot progressing along an approximately straight trajectory over 3.6 s (Fig. 6 e and Supplementary Video SV-3).

Finally, we examined locomotion in geometries that more closely resemble the confined environments for which the robot was designed. We used a 2-mm-long robot containing 100 bubbles with a diameter of 70 µm (Fig. 6 f-inset). The bubbles were distributed across a curved surface designed to approximately match the tube profile. The robot traversed a tortuous tube containing multiple changes in direction while maintaining forward progression (Fig. 6 f and Supplementary Video SV-4). In a branched channel, the robot could also be guided at a T-junction using magnetic steering, directing it into the selected branch (Fig. 6 g and Supplementary Video SV-5). These experiments show that acoustic propulsion can provide the force required for locomotion, while magnetic steering independently controls the direction of travel.

Together, Fig. 6 translates the array-scaling behavior identified above into robot-level operation. The simulations show that distributing bubbles across multiple shorter rails increases force while avoiding the suppression observed in progressively longer arrays. Experimentally, the robot demonstrates controlled locomotion on flat and inclined surfaces, in fluids of increased viscosity, and through tortuous and branched paths. These results support a modular architecture in which acoustic force is increased by adding short parallel rails, while magnetic steering independently controls the direction of travel.

# Methods

## Robot fabrication

The acoustic robots were fabricated by two-photon polymerization using a commercially available system (Photonic Professional GT, Nanoscribe GmbH) equipped with a 10× objective and IP-Q photoresist. After printing, the structures were developed in propylene glycol methyl ether acetate (PGMEA) for 10 min, followed by immersion in isopropyl alcohol (IPA) for 10 min, and subsequently dried under nitrogen gas. Upon immersion of the robots in the testing liquid, either water or phosphate-buffered saline (PBS), gas bubbles were retained within the spherical cavities and served as the acoustic actuators.

For scanning electron microscopy, the samples were coated with approximately 2 nm of platinum using a Leica EM ACE600 coating system. Images were acquired using a Zeiss Gemini LEO 1530 VP scanning electron microscope at an accelerating voltage of 3 kV using the InLens detector. The same coating system was used for deposition of the metallic layers used for magnetic functionalization, as described below.

## Experimental acoustic actuation and imaging

Experiments were performed on a glass substrate to which a piezoelectric buzzer diaphragm (Murata, 25 mm outer diameter) was bonded. A rectangular PDMS chamber fabricated from Sylgard 180, with internal dimensions of approximately 30 × 20 mm and a wall thickness of 5 mm, was plasma bonded to the glass substrate to contain the testing liquid.

Sinusoidal excitation was generated using a Tektronix AFG31000 arbitrary function generator and amplified using a WMA-300 high-voltage amplifier (Falco Systems). Continuous sinusoidal signals were applied at the experimentally identified resonance frequency, with the applied voltages reported as peak-to-peak values (Vpp). The operating frequency was adjusted around resonance based on the observed tracer-particle motion near the bubbles. Robot locomotion was recorded using a FLIR Blackfly camera equipped with a 50-mm lens at 30 frames $s^{-1}$.

## Particle tracking and flow-field reconstruction

Acoustic streaming around the robots was characterized using 5-µm polystyrene tracer particles at a concentration of 5 vol%. Particle motion was recorded using a Phantom T4040 high-speed camera at 300 frames $s^{-1}$. Particle trajectories were extracted using TrackMate in ImageJ, using a Hessian-based detector and the linear assignment problem (LAP) tracker.

The TrackMate spot coordinates were subsequently processed using custom Python scripts. Particle velocities were calculated from frame-to-frame displacements and spatially binned to reconstruct the local mean velocity field. The velocity magnitude was normalized by the maximum velocity magnitude within each dataset and reported as $V/V_{max}$. Streamlines were generated from the spatially averaged velocity components.

The directional distribution of the flow was quantified from the orientation of the particle-displacement vectors. The angular distributions shown in the polar plots were weighted by the corresponding particle speed, i.e. larger particle displacements contributed proportionally more strongly to the reported flow orientation.

## Numerical model

Three-dimensional numerical simulations were performed in COMSOL Multiphysics 6.4. The acoustic field was modeled using the Pressure Acoustics, Frequency Domain and Thermoviscous Acoustics, Frequency Domain interfaces, and the resulting steady acoustic streaming was calculated using the Laminar Flow interface. Built-in material properties for water and air were assigned to the liquid and gas-filled cavity domains, respectively.

For the two-bubble simulations, the geometric parameters were held fixed unless they were explicitly varied in the corresponding parametric sweep. $C_{pitch}$ was set to 1.5 except in the $C_{pitch}$ sweep, $C_{wall}$ was set to 2 except in the $C_{wall}$ sweep, and $C_{orif}$ was set to 0.3 except in the $C_{orif}$ sweep.

## Acoustic model and boundary conditions

The computational domain was divided into separate regions to assign the appropriate material properties and governing equations to each part of the model. Pressure Acoustics was used in the surrounding liquid outside the rail region, including the external liquid domain around the robot. Within the rail region, where viscous and thermal boundary-layer effects near the bubbles and surrounding surfaces were important, the liquid was modeled using Thermoviscous Acoustics. A separate Thermoviscous Acoustics interface was used for the air contained within the spherical cavities. The Pressure Acoustics and Thermoviscous Acoustics regions were coupled using the Acoustic-Thermoviscous Acoustic Boundary multiphysics coupling.

Acoustic excitation was imposed by prescribing a pressure amplitude of 20 kPa on the relevant external surfaces. The selected excitation surfaces defined the Top, Front, and Both-sides acoustic boundary conditions described in the Results. The remaining solid boundaries were treated as sound-hard boundaries, while the upper surface of the surrounding liquid domain was treated as a sound-soft boundary.

## Acoustic streaming and mesh

The frequency-domain acoustic solution was first obtained and subsequently used to calculate the steady streaming flow. Acoustic streaming was coupled to the Laminar Flow interface using the Acoustic Streaming Domain Coupling and Acoustic Streaming Boundary Coupling features. All solid-fluid boundaries in the Laminar Flow model were assigned no-slip conditions, except for the bubble surfaces, which were treated as slip boundaries. The gas-filled cavity domains were included in the acoustic calculations but were not included as fluid domains in the stationary streaming calculation.

The model was discretized using free tetrahedral elements. Thermoviscous boundary layers were resolved using an eight-layer boundary-layer mesh with a stretching factor of 1.2. The first-layer thickness was set to $0.08\delta v$, where the viscous penetration depth was defined as $\delta v = \sqrt{\mu/(\pi f \rho)}$, with $\mu = 1 \times 10^{-3}$ *Pa·s*, $\rho = 1000$ $kg \cdot m^{-3}$, and f the acoustic excitation frequency.

## Resonance frequency and bubble-volume response

Frequency sweeps were performed in 2 kHz increments, and the resonance frequency of each configuration was identified from the maximum mean bubble-volume oscillation amplitude. Subsequent simulations were performed at the corresponding resonance frequency. Shell and no-shell configurations were evaluated at their respective resonance frequencies.

For each bubble, the complex volume oscillation was obtained by surface integration over the spherical bubble surface. The normal displacement was calculated from the complex acoustic velocity as $V = \int((u.n_x + u.n_x + u.n_x)/(i2\pi f))ds$ ,where $u$, $v$, and $w$ are the complex acoustic velocity components, $n_x$, $n_y$, and $n_z$ are the components of the surface normal, and $f$ is the excitation frequency. The real and imaginary parts of this surface integral were extracted separately, and the bubble-volume oscillation amplitude was calculated as $|V| = \sqrt{Re(v)^2 + Im(v)^2}$.

## Flow calculation

The steady volumetric flow generated through the rail was quantified by defining cross-sectional planes near the rail openings and surface-integrating the Y-directed velocity obtained from the Laminar Flow solution,

$Q_{net} = \int (A\, v_2)ds$, where $v_2$ is the steady second-order velocity in the Y direction. Positive and negative values indicate flow in the intended and opposite directions, respectively.

## Force calculation

The force contributions were assembled according to the surfaces and physics interfaces from which they were obtained. In the Y direction, hydrodynamic forces evaluated on the shell, bottom boundary of the rail, rail side walls, and bubble surfaces were summed to obtain the total hydrodynamic contribution. The acoustic contribution was obtained by summing the radiation-force terms evaluated from the Pressure Acoustics and Thermoviscous Acoustics solutions together with the acoustic force acting directly on the bubble surfaces. The total Y-directed force was then calculated as $F_{net,y} = F_{HD,y} + F_{AC,y}$.

The Z-directed force was assembled analogously from the corresponding hydrodynamic and acoustic contributions in the Z direction. The effective gravitational force, defined as the robot weight minus buoyancy, was additionally included in the normal-force balance, $F_{net,z} = F_{HD,z} + F_{AC,z} + F_{g,eff}$.

The detailed expressions used to calculate the individual hydrodynamic, acoustic-radiation, and Bjerknes-force contributions are provided in the SI section.

## Acoustic-pressure asymmetry calculation

Local acoustic-pressure asymmetry around each bubble was evaluated from matched sampling positions on opposite sides of the bubble. The detailed definition and sampling geometry are provided in the SI section.

## Array simulations and collective-response analysis

To quantify how neighboring bubbles influence the oscillatory response of each bubble, full-array simulations were compared with corresponding isolated-bubble simulations. In the isolated-bubble cases, the complete robot geometry and all cavity domains were retained, but only the target bubble was included in the bubble Thermoviscous Acoustics interface. The remaining cavities were therefore physically present but were not acoustically excited. The response of each bubble in the full array was compared with that of the same bubble in the corresponding isolated configuration using $|V_{full}|/|V_{isolated}|$.

Bubble positions were indexed from the front of the robot, with bubble 1 located near the shell opening. Unless otherwise stated, the arrays used $C_{pitch} = 1.5$. For the $_{Dbub}$ = 30 µm arrays, the bubble spacing was therefore 45 µm. The rail length increased with bubble number while maintaining the same pitch and an additional distance of $2D_{bub}$ between the first and last bubbles and the neighboring edges.

For the fixed-length analysis under Both-sides excitation, the rail length was set equal to that of the N = 10 array with $C_{pitch}$ = 1.5. The first and last bubbles remained at the two ends of the array while the number of intermediate bubbles was varied from N = 2 to 10.

The collective oscillatory response of an N-bubble array was quantified as

$$S_2 = \sum_{i=1}^{N} |V_i|^2$$

Defining the mean oscillation amplitude as $\bar{V} = (1/N)\Sigma|V_i|$ and the coefficient of variation as $CV = \sigma V/\bar{V}$, where $\sigma V$ is the population standard deviation of the bubble amplitudes, $S_2$ can equivalently be written as $S_2 = N\,\bar{V}^2(1 + CV^2).$

For comparison across bubble sizes, $S_2$ was scaled as $S_2^* = S_2/10^{-30}\ \mathrm{m}^6$.

For each bubble diameter, the relationship between force and collective bubble response was fitted through the origin according to $F = k(D)S_2$.

The diameter dependence of $k$ was subsequently described by a power law, $k(D) \propto D^p$. To combine all bubble diameters into a single scaling relation, the diameter-corrected collective response was defined as $\Psi^* = S_2^*(D/D_{ref})^p$, with $D_{ref}$ = 50 µm. The global exponent $p$ was determined from the full dataset.

## Magnetic functionalization and robot locomotion

Robots used for locomotion experiments were coated by sputtering deposition machine with a 300-nm nickel layer followed by a 5-nm gold layer. Magnetic steering was provided using an external coil system. A 10 *mT* spatially uniform magnetic field was generated using a 2-axis Helmholtz coil system.

Robots with $D_{bub} = 70$ µm were used for the locomotion experiments. The robots had an overall length of approximately 1.7 mm for flat-surface experiments and approximately 2 mm for experiments in glass tubes. Acoustic excitation frequencies between 30 and 40 kHz were used depending on the individual robot response, with input voltages of approximately 200–300 $mV_{pp}$ unless otherwise stated. Robot trajectories were extracted using TrackMate in Fiji and used to calculate translational velocity.

For inclined-surface experiments, the glass substrate was mounted on a manually adjustable stage that allowed the inclination angle to be varied. The available travel distance was 25 mm. Experiments were performed in PBS and in PBS containing 10 or 20 wt% glycerol. Robot velocity and the fraction of the available distance traveled were determined from the tracked trajectories. A run was considered complete when the robot traversed the full 25-mm course.

For confined-path experiments, glass tubes with an outer diameter of 6 mm and an inner diameter of 2.8 mm were fixed to the glass substrate using adhesive. The robot was propelled acoustically through the tubes while the external magnetic field was used to control its orientation and select the direction of travel at changes in path direction and branch points.